\documentclass[10pt,letterpaper]{article}
\usepackage[letterpaper,textwidth=6.25in,textheight=8.93in,headheight=14pt,headsep=14pt,footskip=28pt]{geometry}
\usepackage[T1]{fontenc}
\usepackage{lmodern,microtype,amsmath,amssymb,amsthm,mathtools,booktabs,graphicx,xcolor,caption,fancyhdr}
\usepackage[round,authoryear]{natbib}
\usepackage{enumitem}
\setlist[itemize]{leftmargin=1.3em,itemsep=3pt,topsep=3pt,parsep=0pt}
\definecolor{navy}{HTML}{222222}
\definecolor{sea}{HTML}{17569A}
\usepackage[colorlinks=true,linkcolor=navy,citecolor=sea,urlcolor=sea,pdftitle={How Many Comparisons Does Self-Play Need? Sparse Tournaments for Preference Optimization},pdfauthor={Matea Luki\'c, Sandro Radovanovi\'c}]{hyperref}
\newtheorem{theorem}{Theorem}

\newtheorem{corollary}[theorem]{Corollary}
\newtheorem{lemma}[theorem]{Lemma}
\newcommand{\E}{\mathbb E}
\newcommand{\one}{\mathbf 1}
\newcommand{\R}{\mathbb R}
\newcommand{\tr}{\operatorname{tr}}
\newcommand{\risk}{\mathcal R}
\newcommand{\calD}{\mathcal D}

\newcommand{\norm}[1]{\lVert #1\rVert}
\newcommand{\lead}[1]{\textbf{#1}\enspace}

\begin{document}
\thispagestyle{empty}
\begin{center}
{\LARGE\bfseries How Many Comparisons Does Self-Play Need?\\[4pt]
Sparse Tournaments for Preference Optimization\par}
\vspace{9pt}
{\normalsize Matea Luki\'c\textsuperscript{1}\qquad Sandro Radovanovi\'c\textsuperscript{2}}\\[3pt]
{\small\textsuperscript{1}Mathematical Institute of the Serbian Academy of Sciences and Arts (MISANU), Belgrade, Serbia\\
\textsuperscript{2}Faculty of Organizational Sciences, University of Belgrade, Belgrade, Serbia}
\end{center}
\begin{abstract}
Self-play preference optimization scores $K$ responses per prompt by judging all $\binom{K}{2}$ pairs, so comparison cost grows quadratically with $K$. We instead randomly assign responses to a sparse comparison graph, judge only its edges, and linearly reconstruct every response's round-robin score with exact conditional unbiasedness, even under cyclic preferences. We derive the minimax-optimal graph and reconstruction rule and show that achieving relative squared error $\epsilon$ requires $\Theta(\min\{K^2,K/\epsilon\})$ comparisons, an order that even adaptive or nonlinear methods cannot improve for large $K$. As a simple calibration-free instantiation for $K=2^d$, a hypercube schedule using $\tfrac{1}{2}K\log_2 K$ pairs attains the leading minimax rate with fixed weights. Across language model self-play experiments, the hypercube cuts squared gradient error by 59--69\% over uniform random pairing at the same budget, reduces end-to-end training time by 25--26\% at $K=8$ and 47\% at $K=16$ relative to a round robin, and outperforms uniform pairing by 1.32--1.86 percentage points on 1,000 fresh prompts.
\end{abstract}

\section{Introduction}
A self-play policy learns from how often its responses win against other draws from the same policy \citep{munos,wu2025sppo}. Consider a prompt with eight responses. A round robin needs 28 comparisons to score them. With a budget of twelve, we can afford three opponents per response on average. Should we choose twelve pairs at random, or make sure that every response faces exactly three opponents?

\begin{figure}[ht]
\centering\includegraphics[width=.96\linewidth]{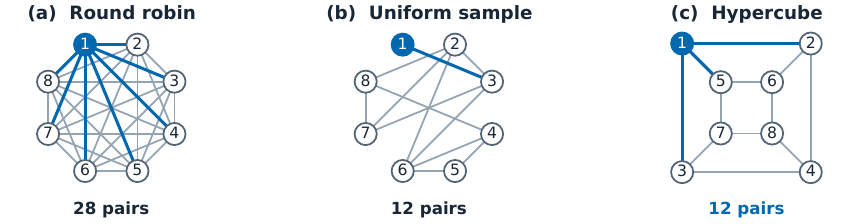}
\caption{\textbf{The same eight responses under three schedules.} Blue edges show the matches of response 1. It has seven opponents in the round robin, one in this uniform draw and three in every cube assignment. The cube also uses indirect comparisons to estimate each response's mean payoff.}
\label{fig:overview}
\end{figure}

The value of a comparison extends beyond its two endpoints. If $A$ beats $B$ by $0.2$ and $B$ beats $C$ by $0.1$, an additive model predicts a margin of $0.3$ for $A$ against $C$. A preference judge may instead favor $C$. The challenge is to use indirect evidence without assuming that the judge admits a scalar ranking.

We study this question by fixing all the payoffs, including those the learner will never observe. Randomly assigning responses to a graph makes the error of a linear reconstruction depend on only two properties of the tournament. One measures the spread of average payoffs. The other measures the part of the payoffs that differences of averages cannot explain. When both are positive, their ratio determines how much to trust indirect evidence and gives an exact criterion for comparing schedules.

Our practical rule needs neither quantity. It assigns binary labels to responses and compares labels that differ in one bit. At sixteen responses, this keeps all sixteen training targets with 32 of 120 pairs. With PairRM, this cuts training from 12.75 to 6.80 H200 hours across three seeds. A fixed challenger leads by 16.61 points against the cube, compared with 16.12 against dense training and 18.37 against uniform sampling.

\section{Self-play as estimation on a finite tournament}\label{sec:setup}
Fix a prompt $x$ and $K\geq3$. Let $y_1,\ldots,y_K$ be responses sampled from the current policy $\pi_t$. We call this set of indexed responses a \emph{slate}. Let $p_{ij}\in[0,1]$ be the probability assigned to the first answer when presenting $(y_i,y_j)$ to a pairwise judge. We query both orders and define
\begin{equation}
 A_{ij}=\tfrac12(p_{ij}-p_{ji}),\qquad A_{ii}=0,\qquad f=\tfrac1K A\one .
 \label{eq:f}
\end{equation}
Thus $A=-A^\top$, $|A_{ij}|\leq 1/2$, and $\one^\top f=0$. The vector $f$ gives the advantage of each answer over a uniformly random slate member, with a self-match scored as a tie. We count one unordered pair as one comparison throughout. Both sparse and dense methods make two directional queries per comparison.

\lead{Learning from all responses.}
The self-play update in \citet{wu2025sppo} motivates regressing log probability changes on empirical win rates. We study the all-response, centered version. Write $d_{\theta,i}=\log \pi_\theta(y_i\mid x)-\log \pi_t(y_i\mid x)$, $H=I-\one\one^\top/K$, and let $\eta>0$ be the target scale. The per-slate loss is
\begin{equation}
 \ell(\theta;f)=\tfrac1K\norm{Hd_\theta-\eta f}_2^2.
 \label{eq:loss}
\end{equation}
Centering removes the unknown common log normalizer in an exponential policy update. Equivalently, the loss fits all differences $d_{\theta,i}-d_{\theta,j}$ to $\eta(f_i-f_j)$. Computing the contrasts after estimating $f$ requires no additional judgments. We use every response for both dense and sparse fitting. This differs from selecting the two extremes for the final regression, as in the experiments of \citet{wu2025sppo}.

\lead{A budgeted estimator.}
Fix a simple graph $G$ on $K$ vertices with $m$ edges. Orient each edge arbitrarily and write $B\in\R^{m\times K}$ for its incidence matrix, with row $e_u^\top-e_v^\top$ for edge $(u,v)$. Let $P$ be a uniform permutation matrix with $(Pv)_u=v_{\sigma(u)}$. For each edge, query $z_{uv}=A_{\sigma(u),\sigma(v)}$. A precomputed matrix $W\in\R^{K\times m}$ yields
\begin{equation}
               \widehat f=P^\top Wz .
 \label{eq:est}
\end{equation}
The procedure samples the permutation before observing any outcomes. We choose $W$ with $\one^\top W=0$, so each estimate is centered. The graph least-squares solution $W=B^\dagger$ recovers $f$ exactly on an additive tournament $A_{ij}=f_i-f_j$ whenever $G$ is connected.

\lead{The fixed cube.}
Let $K=2^d$ with $d\geq2$. Label the vertices by $d$-bit strings and join two if they differ in one bit. Each vertex has degree $d$, giving $m=Kd/2$ unordered comparisons. With $L=B^\top B$, set
\begin{equation}
   T=\big[I+(1-1/K)L\big]^{-1}B^\top,\qquad
   W=\frac{K-1}{\tr(TB)}\,T .
   \label{eq:fixed}
\end{equation}
First, $B^\top z$ adds up the signed margins at each vertex. Solving the linear system smooths these sums over the graph. The last factor puts the result on the scale of the full tournament. Section~\ref{sec:theory} explains why this normalization works, and Section~\ref{sec:graph} shows what it costs to fix the smoothing strength in advance.

\begin{figure}[ht]
\hrule\smallskip
\textbf{Algorithm 1}\quad Sparse tournament self-play with fixed weights
\smallskip\hrule\smallskip
\begin{tabular}{@{}r@{\hspace{.7em}}p{.92\linewidth}@{}}
1 & \textbf{Once} construct the $d$-cube, orient its edges and compute $W$ by \eqref{eq:fixed}.\\
2 & \textbf{For each round} $t$, draw $K$ responses per training prompt from $\pi_t$.\\
3 & \quad \textbf{For each prompt}, independently draw a uniform bijection $\sigma$ from vertices to responses.\\
4 & \qquad Query both orders of each edge and form $z$ by \eqref{eq:f}.\\
5 & \qquad Store $(Wz)_u$ as the target for response $\sigma(u)$ at every vertex $u$.\\
6 & \quad Fit $\pi_{t+1}$ by \eqref{eq:loss} using the stored targets and reference $\pi_t$.\\
\end{tabular}
\smallskip\hrule
\end{figure}

\lead{Cost.}
For small slates, each prompt requires one matrix--vector product after judging. For larger cubes, the Walsh--Hadamard basis diagonalizes $L$. One can accumulate $B^\top z$ and apply the inverse in \eqref{eq:fixed} by two fast transforms with a diagonal scaling between them. This requires $O(K\log K)$ arithmetic and $O(K)$ working memory if edges are streamed (Appendix~\ref{app:rate}).

\section{What random assignment preserves}\label{sec:theory}

\begin{theorem}[Conditional target preservation]\label{th:trace}
For every fixed skew matrix $A$ and every fixed $W$,
\begin{equation}
 \E_P[\widehat f\mid A]=\frac{\tr(WB)}{K-1} f .
 \label{eq:trace}
\end{equation}
Consequently $\tr(WB)=K-1$ is necessary and sufficient for unbiasedness over all tournaments.
\end{theorem}
\begin{proof}
Condition on answer $i$ occupying vertex $u$. Each edge missing $u$ has expected payoff zero by exchanging its two endpoints. Each edge leaving $u$ has expected payoff $\sum_{j\ne i}A_{ij}/(K-1)=Kf_i/(K-1)$, and each incoming edge has the opposite expectation. The expected estimate at $u$ is therefore $(WB)_{uu}Kf_i/(K-1)$. Average over the $K$ equally likely vertices.
\end{proof}

\lead{Implication for training.}
Assume $\tr(WB)=K-1$ and let $\risk(W,G;A)=\E_P\norm{\widehat f-f}^2_2$. Expanding the square in \eqref{eq:loss} and applying Theorem~\ref{th:trace} gives, at every fixed $\theta$,
\begin{equation}
 \E_P\ell(\theta;\widehat f)=\ell(\theta;f)+\frac{\eta^2}{K}\risk(W,G;A),
 \qquad
 \E_P\nabla_\theta\ell(\theta;\widehat f)=\nabla_\theta\ell(\theta;f).
 \label{eq:grad}
\end{equation}
These equalities hold conditional on past rounds whenever the parameters are fixed before the fresh assignment. The equality is for raw gradients. Clipping, optimizer state and future rollouts can all change the trajectory.

\subsection{The two quantities that determine error}
Every tournament decomposes as
\begin{equation}
 A_{ij}=f_i-f_j+C_{ij},\qquad C\one=0,\qquad
 a=\frac{\norm f^2_2}{K-1},\quad b=\frac{\norm C_F^2}{(K-1)(K-2)} .
 \label{eq:mom}
\end{equation}
The first component records differences in average payoffs. The second records deviations from a difference of strengths, as in the gradient and divergence-free components of Hodge ranking \citep{hodgerank}. Even a monotonically transformed difference of strengths can have $b>0$ without reversing any ranking.

\begin{lemma}[Edge second moments]\label{lem:cov}
For a uniform random assignment of a fixed tournament,
\begin{equation}
 \Sigma_G=\E_P[zz^\top]=aBB^\top+b(I_m-BB^\top/K).
 \label{eq:sigma}
\end{equation}
For any trace-normalized map, $\risk(W,G;A)=\tr(W\Sigma_GW^\top)-(K-1)a$.
\end{lemma}
\emph{Why only two moments?} Write $z=BPf+c$, with $c$ the sampled residuals. Averaging over labels gives $\E[Pff^\top P^\top]=aH$. The zero row sums of $C$ make the cross moment vanish. The residual payoffs on incident edges are correlated. In particular, the residual on an edge has variance $b(K-2)/K$, and two edges leaving a common vertex have covariance $-b/K$. These identities follow from the zero row sums of $C$ (Appendix~\ref{app:proof}). Equation~\eqref{eq:sigma} also holds after averaging over a distribution of slates if we replace $a,b$ by their means. This makes it possible to design a single map for many prompts. Only the calibrated comparator estimates moments before training. A change of moments across rounds affects its risk but preserves unbiasedness.

\subsection{Optimal reconstruction from a graph}\label{sec:filter}
Let $B=U\operatorname{diag}(\sqrt{\lambda_j})V^\top$ be a compact singular value decomposition. The $\lambda_j$ are the positive eigenvalues of the graph Laplacian $B^\top B$. A spectral reconstruction uses
\begin{equation}
 W=V\operatorname{diag}(g_j/\sqrt{\lambda_j})U^\top,\qquad
 \sum_j g_j=K-1 .
 \label{eq:W}
\end{equation}
For a connected graph, $g_j=1$ gives least squares. Substituting \eqref{eq:W} into Lemma~\ref{lem:cov} yields
\begin{equation}
 \risk=a\sum_{j=1}^{K-1}(g_j-1)^2
    +b\sum_{j=1}^{K-1}g_j^2\left(\frac1{\lambda_j}-\frac1K\right).
 \label{eq:risk}
\end{equation}
For a disconnected graph we assign zero gain to missing directions and omit them from the second sum. The first term measures distortion of the additive component averaged over assignments. The second describes how inversion of small eigenvalues amplifies nonadditive preferences. The trace constraint lets us damp a noisy direction by transferring its weight to a more reliable one.

\begin{theorem}[Optimal linear reconstruction]\label{th:opt}
For $a,b>0$, define $q(\lambda)=\lambda/[b+(a-b/K)\lambda]$ on $[0,K]$ and $S_G=\sum_j q(\lambda_j)$. Among all fixed unbiased linear maps on the uniformly relabeled graph $G$ with at least one edge, the minimum risk and the gains attaining it are
\begin{equation}
 \risk_G^\star=\frac{(K-1)^2}{S_G}-(K-1)a,
 \qquad g_j^\star=\frac{(K-1)q(\lambda_j)}{S_G}.
 \label{eq:opt}
\end{equation}
\end{theorem}
\begin{proof}
By Cauchy--Schwarz in the Frobenius inner product,
\[
   \tr(WB)^2\leq \norm{W\Sigma_G^{1/2}}_F^2
   \norm{B^\top\Sigma_G^{-1/2}}_F^2
   =\tr(W\Sigma_GW^\top) S_G.
\]
Since $L+L_{\overline G}=KH$ for the complement $\overline G$, all $\lambda_j\leq K$ and $\Sigma_G$ is positive definite. Diagonalizing \eqref{eq:sigma} on the columns of $U$ gives the second factor. Equality holds for $W=(K-1)B^\top\Sigma_G^{-1}/S_G$, which is centered and has the stated gains.
\end{proof}

Only the ratio $r=b/a$ affects the gains. For a connected graph, $r=0$ recovers least squares. At $r=K$, the map becomes a rescaled incidence transpose, so each answer uses only its own matches. For $0<r<K$, the optimal map is proportional to $[I+(1/r-1/K)L]^{-1}B^\top$, the generalized row sum rule \citep{chebotarev,csato}. Equation~\eqref{eq:opt} determines both the smoothing coefficient and the normalization for estimating cardinal payoffs. Setting the \emph{design} ratio to one gives \eqref{eq:fixed}. Using the wrong pilot ratio changes risk but leaves Theorem~\ref{th:trace} intact.

\section{Choosing the tournament}\label{sec:graph}
Theorem~\ref{th:opt} suggests maximizing $S_G$ over graphs with $m$ edges. We now show that this choice solves a broader design problem in which the estimator may randomize the graph itself.

\begin{theorem}[Minimax comparison design]\label{th:minimax}
Fix $1\leq m\leq \binom K2$. Let $\mathcal A_{a,b}$ be the class of skew matrices with $|A_{ij}|\leq 1/2$ and prescribed positive moments $a,b$ in \eqref{eq:mom}. Assume this class is nonempty. A design $\calD$ selects at most $m$ distinct edges and a linear map using randomness independent of the tournament. Require unbiasedness for every bounded skew tournament. Then
\begin{equation}
 \inf_{\calD}\ \sup_{A\in\mathcal A_{a,b}}
       \E_{\calD}\norm{\widehat f-f}^2_2
 =\frac{(K-1)^2}{\max_{G:\,|E(G)|=m} S_G}-(K-1)a .
 \label{eq:minimax}
\end{equation}
A maximizing graph with uniform vertex assignment and the map in \eqref{eq:opt} attains the bound.
\end{theorem}
\begin{proof}
We can pad any design to $m$ edges with zero coefficients. Fix a tournament in the class and average the design's risk over a uniform relabeling of that tournament. This average is bounded above by its worst-case risk. Conditional on a design draw $(G,W)$, relabeling the input and undoing the permutation on the output gives exactly \eqref{eq:est}. Unbiasedness of the overall design and \eqref{eq:trace} imply $\E_{\calD}\tr(WB)=K-1$, even when individual draws have different traces. Consequently
\[
 (K-1)^2\leq\E_{\calD}\tr(W\Sigma_GW^\top)\,\E_{\calD} S_G
 \leq\E_{\calD}\tr(W\Sigma_GW^\top)\max_G S_G .
\]
Subtract the target energy $(K-1)a$ from the resulting lower bound on the second moment. The construction of Theorem~\ref{th:opt} attains it for every tournament in the class.
\end{proof}

A single graph with a fresh random permutation attains the minimax value. The same bound with $\E_{\calD}S_G$ in place of $\max_G S_G$ quantifies the price of committing to a given graph distribution. We use this refinement to separate the contribution of graph design from that of reconstruction.

\subsection{How many comparisons suffice?}
Let $R$ denote risk divided by the dense target energy $(K-1)a$. Write $N=\binom K2$ and let $m_\epsilon$ be the least budget for which the minimax $R$ is at most $\epsilon$ in Theorem~\ref{th:minimax}. We compare against sampling $m$ distinct pairs uniformly and scaling each observed payoff by the inverse inclusion probability $N/m$ before taking row means. We call this Horvitz--Thompson estimator uniform HT \citep{ht}.

\begin{corollary}[Comparison budget]\label{cor:budget}
Fix $r=b/a>0$ and take $K>r$. For $0<\epsilon\leq1$,
\[
 \frac{rK(K-1)}{2(K\epsilon+r)}
 \ \leq\ m_\epsilon\ \leq\
 \left\lceil\frac{ND}{D+(N-1)\epsilon}\right\rceil,\qquad
 D=(K-2)\left(1+\frac{Nr}{K^2}\right).
\]
Thus $m_\epsilon=\Theta_r(\min\{K^2,K/\epsilon\})$.
\end{corollary}
\begin{proof}
The function $q$ is concave for $K>r$. Jensen's inequality over the $K-1$ centered Laplacian eigenvalues, including zeros, gives $R\geq r[(K-1)/(2m)-1/K]$ since their sum is $2m$. For the upper bound, uniform HT has $R=D(N-m)/[m(N-1)]$ by finite-population sampling (Appendix~\ref{app:ht}). Solve both inequalities for $m$. The order follows from $D=\Theta_r(K)$.
\end{proof}

At fixed relative error a linear number of comparisons suffices, while vanishing error requires diverging degree.

\lead{Limits of adaptive and nonlinear methods.}
Theorem~\ref{th:minimax} restricts to unbiased, nonadaptive linear rules on the exact-moment shell $\mathcal A_{a,b}$. On that exact shell, adaptivity breaks the barrier at the entry-bound ceiling: at $a=(K+1)/(12K)$ and $b=1/12$, we have $2a+(1-2/K)b=1/4$, forcing $|A_{ij}|=\tfrac12$ and maximal score variance, so every $A\in\mathcal A_{a,b}$ is transitive \citep{landau1953}. Adaptive sorting then recovers $f$ with zero error in $K\lceil\log_2 K\rceil$ comparisons while $R_{\min}=\Omega(1/\log K)$.

To avoid boundary rigidity while keeping Theorem~\ref{th:minimax}'s upper bound unchanged (unbiased linear risk is nondecreasing in $a,b$), pass to the moment-bounded class $\mathcal A_{\le a,\le b}=\{A=-A^\top:|A_{ij}|\leq\tfrac12,\, a(A)\leq a,\, b(A)\leq b\}$, normalizing squared error by the cap $(K-1)a$. A sequential adaptive, randomized $m$-query procedure may select each pair $e_t$ using external randomness and prior outcomes and output any measurable $\widehat f\in\R^K$ (possibly biased or nonlinear). Write $R_{\min}$ for Theorem~\ref{th:minimax}'s normalized risk and $R_{\mathrm J}=r[(K-1)/(2m)-1/K]$ for Corollary~\ref{cor:budget}'s Jensen bound.

\begin{theorem}[Adaptive and nonlinear lower bounds]\label{th:adaptive}
Fix $r=b/a>0$ and let $1\leq m<\binom K2$.
\begin{enumerate}[leftmargin=1.5em,itemsep=1pt,topsep=1pt,parsep=0pt]
\item[\textup{(i)}] \emph{Exact Gaussian prior.} With complete-graph incidence matrix $B_K\in\R^{N\times K}$, draw $f\sim\mathcal N(0,aH)$ independently of $c_K\sim\mathcal N(0,b(I_N-B_KB_K^\top/K))$ on the edges of $K_K$ and set $A=B_Kf+c_K$ (so $\operatorname{Cov}(A|_G)=\Sigma_G$ in Lemma~\ref{lem:cov}). For every $K\geq 3$ and every adaptive $m$-query estimator $\widehat f$, $\E_{A\sim\pi_{a,b}}\norm{\widehat f-f}_2^2/[(K-1)a]\geq R_{\min}/(1+R_{\min})$, with equality attained nonadaptively by a maximizing graph $G^\star$ and linear shrinkage $\frac{1}{1+R_{\min}}W^\star z$.
\item[\textup{(ii)}] \emph{Large-$K$ moment-bounded class.} Let $c_0=\tfrac13-\tfrac{2}{\pi^2}\approx 0.1307$ and $\kappa=\pi^2 c_0\approx 1.290$. As $K\to\infty$ at fixed $r>0$ through feasible $(a,b)$:
\begin{itemize}[leftmargin=1.2em,itemsep=1pt,topsep=1pt]
\item \emph{Weak margins or unbounded entries:} if either the $|A_{ij}|\leq\tfrac12$ cap is omitted or $2a+b\leq (80\log K)^{-1}$, every adaptive $m$-query estimator obeys $\sup_{A\in\mathcal A_{\le a,\le b}}\E\norm{\widehat f-f}_2^2/[(K-1)a]\geq (1-o_r(1))\,R_{\min}/(1+R_{\min})$.
\item \emph{Arbitrary feasible bounded entries:} for every feasible $(a,b)$ with $|A_{ij}|\leq\tfrac12$, every adaptive $m$-query estimator obeys $\sup_{A\in\mathcal A_{\le a,\le b}}\E\norm{\widehat f-f}_2^2/[(K-1)a]\geq (1-o_r(1))\,\frac{\gamma}{\kappa}\,\frac{R_{\mathrm J}}{1+R_{\mathrm J}}$, where $\gamma=\min\{1,c_0/[4(2\sqrt{a-b/K}+\sqrt b)^2]\}\geq c_0/3$ (so $\gamma/\kappa\geq 1/(3\pi^2)\approx 0.034$, and $1/\kappa\approx 0.775$ when $2\sqrt{a-b/K}+\sqrt b\leq\sqrt{c_0}/2\approx 0.181$). Thus for any $\epsilon\in(0,(8\pi^2)^{-1}]$ and large $K$, normalized worst-case error $\epsilon$ on $\mathcal A_{\le a,\le b}$ still requires $m\geq rK(K-1)/[2(8\pi^2 K\epsilon+r)]=\Omega_r(\min\{K^2,K/\epsilon\})$ comparisons.
\end{itemize}
\end{enumerate}
\end{theorem}

Part~(i) connects Lemma~\ref{lem:cov} to Gaussian experimental design \citep{chaloner1995,traub1988}: because Gaussian posterior covariance depends only on the queried graph, adaptivity cannot reduce prior-averaged risk below $R_{\min}/(1+R_{\min})$, which coincides with $R_{\min}$ to leading order when $R_{\min}$ is small. Part~(ii) extends this guarantee to worst-case estimation on $\mathcal A_{\le a,\le b}$ as $K\to\infty$: the Gaussian prior preserves the exact leading constant in the weak-margin (or unbounded) regime, while a compactly supported cosine-squared prior and an adaptive van Trees inequality \citep{gill1995} preserve the $\Theta_r(\min\{K^2,K/\epsilon\})$ comparison budget across all feasible bounded-entry classes (Appendix~\ref{app:adaptive}). This leaves a practical question: how much accuracy can a structured design buy at the same cost as uniform sampling?

\subsection{The price of fixed weights}
Use $s$ for the ratio supplied to the reconstruction map and reserve $r$ for the actual tournament. Equation~\eqref{eq:opt} gives gains proportional to $[1+s(1/\lambda_j-1/K)]^{-1}$ on the cube. We include $s=0$ for least squares. Let $R_s(r)$ be the normalized risk of this cube.

\begin{corollary}[Efficiency without calibration]\label{cor:rate}
For $K=2^d$ and $m=Kd/2$, let $d\to\infty$ through feasible moment classes with fixed $r>0$. Write $R_{\min}(r)$ for the minimax normalized risk. For every fixed $s\geq0$,
\[
 R_{\min}(r)=\frac{r}{d}+O_r(d^{-2}),\qquad R_s(r)=\frac{r}{d}+O_{r,s}(d^{-2}),\qquad
 R_s(r)-R_r(r)=O_{r,s}(d^{-3}).
\]
Uniform HT has normalized risk $(2+r)/d+O_r(d^{-2})$.
\end{corollary}
The lower bound follows from Corollary~\ref{cor:budget}'s Jensen argument. The cube's Laplacian eigenvalues concentrate around $d$. Most directions therefore need nearly identical gains. Changing a fixed design ratio perturbs these gains only slightly, and excess risk is quadratic in the perturbation (Appendix~\ref{app:rate}).

Fixed weights and least squares share the leading term. Their difference matters for small slates. At $K=8$ the risks, rounded to five decimals, are
\[
 R_1(r)\simeq 0.01223+0.19290r,\qquad R_0(r)\simeq 0.22024r .
\]
Least squares recovers an additive tournament exactly. The fixed rule accepts a small additive error to reduce sensitivity to cycles and has lower risk for $r>0.44749$. Both training judges lie above this threshold on the pilot slates. The value $s=1$ gives a simple common rule across judges. The corollary does not single it out as the best finite-sample choice.

\section{Experiments}
\subsection{Recovering round-robin targets}\label{sec:replay}
\lead{How many pairs buy the same accuracy?}
At $K=8$ we evaluate the criterion of Theorem~\ref{th:minimax} on a set covering every simple graph up to isomorphism, including disconnected graphs. We estimate $r$ as the ratio of mean $b$ to mean $a$ on 120 complete pilot slates per judge. Only the calibrated method uses these estimates in training.

At twelve edges, the minimum normalized risks are 0.1569 for PairRM ($r=0.760$) and 0.1154 for Qwen2.5-7B-Instruct ($r=0.552$). The fixed cube achieves 0.1589 and 0.1188, respectively, within 3\% of each optimum. Uniform HT requires at least \textbf{19 and 20 pairs}, respectively, to match these predicted errors.

\begin{figure}[ht]
\centering\includegraphics[width=\linewidth]{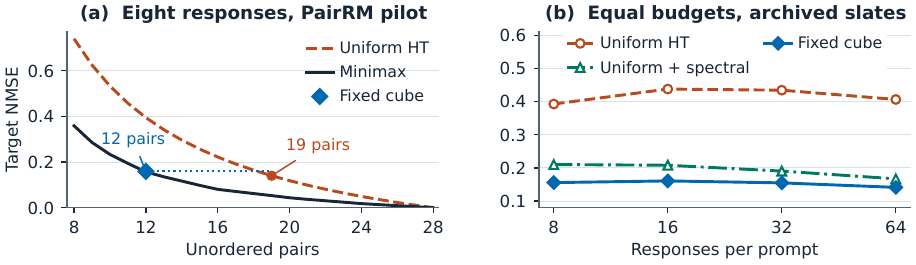}
\caption{\textbf{Comparison budgets and target error.} (a) At eight responses, the fixed cube lies close to the minimax curve. Uniform HT first reaches its error at 19 pairs. (b) With $K\log_2 K/2$ pairs, changing the reconstruction while keeping uniform pairs closes much of the gap. Each point uses the same 60 archived prompts. Lower is better.}
\label{fig:risk}
\end{figure}

\lead{What accounts for the gain?}
We use 60 separate, fully judged PairRM tournaments of 64 answers and form nested prefixes of size 8 to 64. For each prefix size we compute target NMSE as the sum of expected squared errors divided by the sum of dense target energies. At eight responses, uniform HT scores 0.393. Keeping its random edge sets and using spectral reconstruction at design ratio one reduces error to 0.210. Choosing a cube reduces it further to 0.156 (Figure~\ref{fig:risk}b). Thus both reconstruction and opponent selection matter. Across sizes, the fixed cube reduces error by 60--65\% relative to HT. Random regular graphs are close and marginally ahead at 64 (Appendix~\ref{app:replay}).

\subsection{From target error to gradient error}\label{sec:grad}
The model can amplify errors in some target directions and ignore others. We compare sparse and dense gradients $\widehat{\mathbf g}_x,\mathbf g_x$ at the start of rounds one and three of dense $K=8$ training. On 32 fixed slates per judge and round (seed 42), the response gradient Gram matrix lets us average over all $8!$ cube assignments and evaluate HT analytically (Appendix~\ref{app:grad}). We report
\begin{equation}
 \mathrm{GNMSE}=\textstyle\sum_x\E\norm{\widehat{\mathbf g}_x-\mathbf g_x}^2\,/\,\sum_x\norm{\mathbf g_x}^2.
 \label{eq:gnmse}
\end{equation}

\begin{table}[ht]
\centering\small
\caption{\textbf{Gradient error with twelve comparisons.} LS, calibrated and fixed share a cube. The last column gives fixed minus uniform HT with a paired 95\% prompt interval.}
\label{tab:grad}
\begin{tabular*}{\linewidth}{@{\extracolsep{\fill}}lrrrrrr@{}}
\toprule
Judge & Round & Uniform HT & Cube LS & Calibrated & Fixed & Difference [95\% interval]\\
\midrule
PairRM & 1 & .379 & .162 & .154 & .155 & $-.224\;[-.240,-.206]$\\
 & 3 & .374 & .157 & .147 & .147 & $-.227\;[-.241,-.213]$\\
Qwen 7B & 1 & .330 & .105 & .100 & .102 & $-.229\;[-.237,-.218]$\\
 & 3 & .355 & .126 & .120 & .122 & $-.233\;[-.247,-.219]$\\
\bottomrule
\end{tabular*}
\end{table}

The fixed cube reduces squared gradient error by 59--69\% relative to HT (Table~\ref{tab:grad}). Least squares on the cube accounts for most of the gain. Fixed spectral weights lower its remaining error by 3--6\% and come within 2\% of calibrated reconstruction in every condition. These measurements isolate the effect on a single slate before clipping and optimization.

\subsection{Online self-play}\label{sec:online}
We train Qwen2.5-1.5B-Instruct \citep{qwen} for three rounds of 500 prompts with PairRM \citep{jiang2023llmblender} at $K=8,16$ and Qwen2.5-7B-Instruct at $K=8$. We compare dense, uniform HT and fixed cube training, adding the calibrated cube at $K=8$. Three seeds yield 33 checkpoints. Within each setting and seed, methods share first-round responses and generate their own thereafter. Sparse runs query only selected pairs.

\lead{Preference evaluation.}
Qwen2.5-14B-Instruct judges both orders. For prompts $X$ and challengers $\mathcal C$, we define challenger advantage in percentage points by
\begin{equation}
  \mathrm{Gap}(\pi)=100\max_{c\in\mathcal C}
  \frac1{|X|}\sum_{x\in X}\left[p_{\rm sym}(c(x)\succ\pi(x)\mid x)-\tfrac12\right].
  \label{eq:gap}
\end{equation}
We maximize after averaging, so a single challenger must perform well across prompts. Lower gaps favor the policy. Of five challengers on 200 initial prompts, Qwen 7B led against the initial controls. We fixed it as the sole challenger on 1,000 fresh prompts. Skywork-Reward \citep{liu2024skywork} separately compares each policy directly with dense training (Appendix~\ref{app:protocol}).

\begin{table}[ht]
\centering\small
\caption{\textbf{Online self-play with all responses retained.} Pairs are per prompt. Hours sum three training stages over three seeds. Gap columns give means with sample standard deviations across seeds. Skywork reports the percentage of wins against dense on the fresh panel, with half credit for ties.}
\label{tab:policy}
\begin{tabular*}{\linewidth}{@{\extracolsep{\fill}}llrrrrr@{}}
\toprule
Training & & & & \multicolumn{2}{c}{Challenger gap (pp) $\downarrow$} & Skywork\\
\cmidrule(lr){5-6}
judge & Method & Pairs & Hours & Five, 200 & Fixed, 1,000 & vs.\ dense $\uparrow$\\
\midrule
PairRM & Dense & 28 & 5.18 & 21.60 (1.31) & 17.71 (1.22) & 50.0\\
$K=8$ & Uniform HT & 12 & 3.78 & 22.53 (2.21) & 18.76 (1.66) & 52.7\\
 & Calibrated cube & 12 & 3.78 & 21.90 (1.12) & 18.04 (1.78) & 55.5\\
 & \textbf{Fixed cube} & 12 & 3.84 & 20.61 (2.45) & 16.91 (2.11) & 54.2\\
\midrule
Qwen 7B & Dense & 28 & 4.39 & 20.30 (1.33) & 16.49 (1.79) & 50.0\\
$K=8$ & Uniform HT & 12 & 3.24 & 20.32 (2.69) & 16.50 (1.50) & 53.4\\
 & Calibrated cube & 12 & 3.24 & 19.92 (0.64) & 16.54 (1.47) & 54.7\\
 & \textbf{Fixed cube} & 12 & 3.27 & 20.04 (0.46) & 15.18 (0.62) & 52.6\\
\midrule
PairRM & Dense & 120 & 12.75 & 19.31 (2.68) & 16.12 (1.60) & 50.0\\
$K=16$ & Uniform HT & 32 & 6.82 & 23.32 (1.12) & 18.37 (0.69) & 58.2\\
 & \textbf{Fixed cube} & 32 & 6.80 & 21.50 (0.85) & 16.61 (0.65) & 57.3\\
\bottomrule
\end{tabular*}
\end{table}

\begin{figure}[ht]
\centering\includegraphics[width=\linewidth]{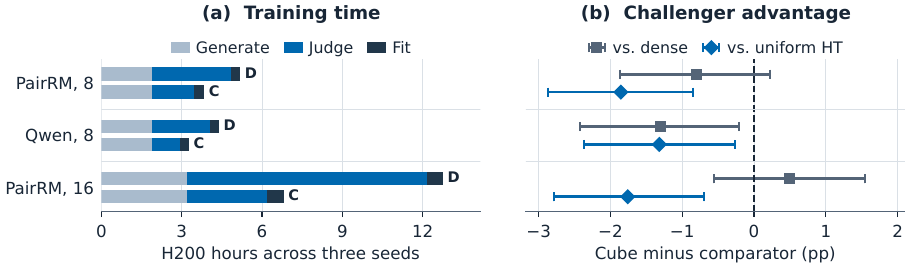}
\caption{\textbf{Cost and preference quality.} (a) Dense (D) and fixed cube (C) runs share the first round of generation, charged in full to each. (b) Change in challenger gap on 1,000 fresh prompts. Negative values favor the cube. Bars are paired 95\% prompt intervals conditional on the three trained policies per method.}
\label{fig:cost}
\end{figure}

\lead{Where does the time go?}
At eight responses the fixed cube saves 25.9\% of measured time with PairRM and 25.5\% with Qwen 7B. At sixteen, judging consumes 70\% of dense training. Replacing 120 pairs with 32 cuts judging from 8.97 to 2.98 hours, saving 46.6\% overall (Figure~\ref{fig:cost}a).

\lead{What does structure buy at equal cost?}
Switching from uniform HT to the fixed cube reduces the fresh-panel gap by 1.86, 1.32 and 1.76 points (Table~\ref{tab:policy}). The same ordering holds with five challengers. All three fresh-panel prompt intervals exclude zero. Resampling seeds as well brings zero into the Qwen-trained interval (Appendix~\ref{app:intervals}). Skywork scores against dense training do not consistently order the sparse methods.

\lead{How close is the cube to dense training?}
At eight responses, the fixed cube has a smaller mean gap on both panels under both judges. At sixteen, dense training has a smaller gap by 0.49 points on the fresh panel and 2.19 on the initial panel. Skywork favors the cube over dense in 57.3\% of fresh comparisons at sixteen, falling to 55.3\% after adjusting for length. A direct win against dense training and a smaller mean disadvantage against a fixed opponent are distinct outcomes.

\section{Related work}
\lead{Self-play.}
Nash learning from human feedback and SPPO define learning signals through pairwise games \citep{munos,wu2025sppo}. REBEL fits reward differences \citep{gao2024rebel}, S-SPPO calibrates supervision by semantic similarity \citep{ssppo}, and Sparse Hodge Preference Optimization models cyclic preferences \citep{shpo}. We hold the game fixed and estimate its average payoffs.

\lead{Comparison selection.}
\citet{pairs} study which pairs to label for DPO \citep{rafailov2023dpo}. Tournament methods use anchors \citep{tsrl}, seeded elimination \citep{arena} or selected reasoning traces \citep{reason}. Our constraint is to preserve every round-robin target in expectation, including on cyclic tournaments.

\lead{Ranking, sampling and adaptive limits.}
Our targets are centered Borda scores \citep{borda}. HodgeRank separates differences from cyclic flows \citep{hodgerank}, spectral design improves ranking under noise \citep{osting}, and generalized row sums smooth scores over a graph \citep{chebotarev,csato}. Unlike incomplete $U$-statistics for aggregates \citep{u,kong}, our target is a vector with shared observations. In active \emph{ordinal} ranking and top-$k$ selection, adaptivity helps by focusing comparisons on close pairs \citep{heckel2019}. By contrast, estimating the full cardinal Borda vector in $\ell_2$ connects to Gaussian non-adaptivity in experimental design and information-based complexity \citep{chaloner1995,traub1988} and adaptive sensing limits \citep{ariascastro2013}; Theorem~\ref{th:adaptive} pairs this with an adaptive van Trees bound \citep{gill1995} for bounded-entry tournaments.

\section{Discussion}
Twelve comparisons suffice to give eight responses a training signal close to the round robin in our experiments. At sixteen responses the cube nearly halves training time, with a small increase in the fixed challenger's advantage. The design criterion applies at any slate size. Our online evidence covers one policy backbone. A next question is how to split a fixed budget between more prompts, more responses and more opponents per response.

\clearpage
\begingroup\small
\bibliographystyle{plainnat}
\bibliography{references}
\endgroup
\clearpage
\appendix
\small
\section{Proofs and design formulas}\label{app:proof}
\subsection{Edge moments and the source of dependence}
Write $z=BPf+c$, where $c_{uv}=C_{\sigma(u),\sigma(v)}$. Since $\one^\top f=0$, uniform assignment yields $\E[Pff^\top P^\top]=aH$. Thus the additive field has second moment $aBB^\top$. The cross moment between $Pf$ and $c$ vanishes. At an endpoint this follows by summing a row or column of $C$ conditional on that endpoint. At any other vertex we exchange the two endpoints.

For a fixed edge, $\E c_{uv}^2=\norm C_F^2/[K(K-1)]=b(K-2)/K$. The product of residuals on disjoint edges has mean zero by swapping endpoints of the first edge. For two outgoing edges $(u,v),(u,w)$, condition on $\sigma(u)=i$. Sampling without replacement from row $i$ gives
\[
 \E[c_{uv}c_{uw}\mid \sigma(u)=i]
 =\frac{(\sum_{j\ne i}C_{ij})^2-\sum_{j\ne i}C_{ij}^2}{(K-1)(K-2)}.
\]
Averaging over $i$ gives $-b/K$. Reversing either orientation flips the sign. The diagonal of $BB^\top$ is two and its off-diagonal entries are zero or signed incidences. This proves \eqref{eq:sigma}. Finally, undoing a permutation preserves length, and $\E\langle\widehat f,f\rangle=\norm f^2$ by Theorem~\ref{th:trace}. Expanding the squared error proves the second claim of Lemma~\ref{lem:cov}.

\subsection{Uniform pairs and optimal reconstruction under a fixed sampling law}\label{app:ht}
Write $N=\binom K2$. Orient the complete graph by increasing answer index. For $e=(i,j)$ define $v_e=A_{ij}(e_i-e_j)/K$, where $e_i$ denotes a coordinate vector. Then $\sum_e v_e=f$. A uniform subset $F$ of $m$ edges gives the Horvitz--Thompson estimate $(N/m)\sum_{e\in F}v_e$. The inclusion probabilities are $m/N$ for one edge and $m(m-1)/[N(N-1)]$ for two distinct edges. Direct expansion gives
\begin{align}
 \risk_{\rm HT}
 &=\frac{N-m}{m(N-1)}\left(N\sum_e\norm{v_e}^2-\norm f^2\right)\\
 &=\frac{N-m}{m(N-1)}
 \left((K-2)(K-1)a+\frac{N(K-1)(K-2)}{K^2}b\right).
 \label{eq:ht}
\end{align}
Here $\sum_e\norm{v_e}^2=\norm A_F^2/K^2$ and $\norm A_F^2=2K\norm f^2+\norm C_F^2$ by orthogonality.

For any prescribed distribution of graph templates followed by uniform assignment, replace the denominator $S_G$ in \eqref{eq:opt} by $\E_G S_G$ in the gain formula. The expected trace is $K-1$, and equality holds in the joint Cauchy--Schwarz bound of Theorem~\ref{th:minimax}. This gives optimal linear reconstruction at the design moments for that graph law. In particular, a uniform distribution over \emph{labeled} edge sets is invariant under an additional random permutation. The corresponding estimator can put more weight on informative draws. It remains unbiased across the law even though its trace varies across graphs.

To evaluate such a map at a different pair of moments, apply \eqref{eq:trace} conditionally. For a particular graph, $\E_P\langle\widehat f,f\rangle=a\tr(WB)$, so the error is
\[
 \tr(W\Sigma_GW^\top)-2a\tr(WB)+(K-1)a.
\]
For spectral maps this is exactly \eqref{eq:risk}, including zero gains for missing directions. The simpler second-moment subtraction in Lemma~\ref{lem:cov} applies after averaging over the graph law when only the expected trace is constrained.

\subsection{Efficiency of the hypercube}\label{app:rate}
\lead{Lower bound.}
Write $h(\lambda)=a q(\lambda)=\lambda/[r+(1-r/K)\lambda]$. This function is concave for $K>r>0$. Let $\bar h$ average it over the $K-1$ centered Laplacian eigenvalues, including zeros. For $m=Kd/2$, the normalized optimum on each graph obeys
\begin{equation}
 \bar h^{-1}-1\ \geq\ h(2m/(K-1))^{-1}-1
   =r\left(\frac{K-1}{2m}-\frac1K\right)=r/d+O_r(1/K).
 \label{eq:jensen}
\end{equation}
The inequality uses Jensen's inequality and the Laplacian trace. It passes to the minimax optimum by Theorem~\ref{th:minimax}.

\lead{Spectrum and implementation.}
On the cube, the characters $\chi_S(u)=(-1)^{\sum_{i\in S}u_i}$ for subsets $S$ of the $d$ coordinates form an orthogonal basis. Flipping coordinate $i$ changes the sign exactly when $i\in S$. Thus the Laplacian has eigenvalue $2|S|$ on $\chi_S$. To apply \eqref{eq:fixed}, accumulate $B^\top z$, take its Walsh--Hadamard transform, set the constant coefficient to zero and divide the others by $1+(1-1/K)2|S|$. Invert the transform and multiply by $(K-1)/\tr(TB)$, where
\[
 \tr(TB)=\sum_{j=1}^d\binom dj\frac{2j}{1+(1-1/K)2j}.
\]
Each transform has $d$ stages of $K/2$ additions and $K/2$ subtractions.
 
\lead{Upper bound.}
Let $\Lambda$ have law $2\,\mathrm{Binomial}(d,1/2)$, and let $\E_+$ denote expectation conditional on $\Lambda>0$. Thus $\E_+$ averages over the nonconstant modes. Put $Z=1/\Lambda-1/K$ on this event. The least-squares cube has normalized risk $r\E_+Z$. The unconditional mean and variance of $\Lambda$ are both $d$. The probability of $|\Lambda-d|>d/2$ is at most $2\exp(-d/8)$ by Hoeffding's inequality. On the complementary event,
\[
 \frac1\Lambda=\frac1d-\frac{\Lambda-d}{d^2}+\frac{(\Lambda-d)^2}{\Lambda d^2},
 \qquad
 \left|\frac1\Lambda-\frac1d\right|\leq \frac{2|\Lambda-d|}{d^2}.
\]
The reciprocal is bounded by $1/2$ on the positive tail and the omitted zero mode has probability $1/K$. Taking expectations in the identity and squaring the inequality gives $\E_+Z=1/d+O(d^{-2})$ and $\operatorname{Var}_+(Z)=O(d^{-3})$. Least squares and \eqref{eq:jensen} now bound the minimax risk and the optimal cube risk on both sides.

\lead{Cost of a fixed design ratio.}\label{app:mismatch}
Let $h_s(Z)=(1+sZ)^{-1}$ and $g_s=h_s/\E_+h_s$. Equation~\eqref{eq:risk} and $\E_+g_s=1$ give
\begin{equation}
 R_s(r)-R_r(r)=\E_+\big[(1+rZ)(g_s-g_r)^2\big].
 \label{eq:regret}
\end{equation}
Indeed $(1+rZ)g_r$ is constant, so the cross term vanishes. Since $Z\in[0,1/2]$, $h_s$ is $s$-Lipschitz and $\E_+h_s\geq (1+s/2)^{-1}$. Hence $\E_+(g_s-1)^2\leq s^2(1+s/2)^2\operatorname{Var}_+(Z)=O_s(d^{-3})$. Applying this estimate at $s$ and $r$ in \eqref{eq:regret} proves the excess-risk bound. Equation~\eqref{eq:ht} gives the uniform HT expansion in Corollary~\ref{cor:rate}.

At eight responses, the positive eigenvalues are $2,4,6$ with multiplicities $3,3,1$. Substitution gives $R_1(r)=13168/1076403+(1661107/8611224)r$ and $R_0(r)=37r/168$. The crossover is $r=46088/102993$.

\subsection{Limits of adaptive and nonlinear estimation}\label{app:adaptive}
Fix a canonical orientation $e=(i,j)$ with $i<j$ for every unordered pair in $E(K_K)$, so querying $e$ returns $A_{ij}$ (and determines $A_{ji}=-A_{ij}$). A randomized sequential $m$-query procedure draws external randomness $\xi$ independent of $A$, selects $e_t$ at step $t=1,\dots,m$ from a kernel $Q_t(\cdot\mid\xi,e_1,z_1,\dots,e_{t-1},z_{t-1})$ with $z_s=A_{e_s}$, and outputs a measurable $\widehat f=\psi(\xi,\vec e,z)\in\R^K$. Since $A$ is deterministic once drawn, repeating a previously queried edge or stopping early reveals no new information; by simulating repeats internally and spending unused queries on arbitrary unqueried edges whose outcomes are ignored, we assume without loss of generality that $\vec e=(e_1,\dots,e_m)$ consists of $m$ distinct edges (so the realized graph $G=\{e_1,\dots,e_m\}$ has $|E(G)|=m$). Also note that Theorem~\ref{th:minimax}'s upper bound holds unchanged on $\mathcal A_{\le a,\le b}$ because linear unbiased risk \eqref{eq:risk} is linear with nonnegative coefficients in $a(A)$ and $b(A)$.

\lead{Proof of Theorem~\ref{th:adaptive}(i) (Gaussian prior).}
Let $B_K\in\R^{N\times K}$ be the incidence matrix of $K_K$, $H=I_K-\one\one^\top/K$, and $P_{\mathcal C}=I_N-B_KB_K^\top/K$. Under $\pi_{a,b}$, $f\sim\mathcal N(0,aH)$ and $c_K\sim\mathcal N(0,bP_{\mathcal C})$ are independent, and $A_e=(B_Kf)_e+(c_K)_e$. Since $B_K^\top P_{\mathcal C}=0$, the skew matrix $C$ formed from $c_K$ satisfies $C\one=0$ a.s.; moreover $\E\norm{f}_2^2=a\tr(H)=(K-1)a$ and $\E\norm{C}_F^2=2b\tr(P_{\mathcal C})=b(K-1)(K-2)$. For any subgraph $G$ with incidence matrix $B$, $(f,A|_G)$ is jointly mean-zero Gaussian with $\operatorname{Cov}(f,A|_G)=aHB^\top=aB^\top$ and $\operatorname{Cov}(A|_G)=aBB^\top+b(I_m-BB^\top/K)=\Sigma_G$, which is strictly positive definite for all $a,b>0$ (Theorem~\ref{th:opt}). Writing $B=U\operatorname{diag}(\sqrt{\lambda_j})V^\top$ for the compact SVD over positive eigenvalues $\lambda_j>0$ of $L=B^\top B$, we have $\Sigma_G u_j=[b+(a-b/K)\lambda_j]u_j$, so $\tr(B^\top\Sigma_G^{-1}B)=\sum_{\lambda_j>0}q(\lambda_j)=S_G$ (since $q(0)=0$; this holds even if $G$ is disconnected). Hence the posterior covariance $\operatorname{Cov}(f\mid A|_G)=aH-a^2B^\top\Sigma_G^{-1}B$ does not depend on the values $A|_G$ and has trace
\[
 \risk_{\mathrm B}(G)=(K-1)a-a^2S_G\;\geq\;(K-1)a-a^2\max_{|E(G')|=m}S_{G'}=\frac{R_{\min}}{1+R_{\min}}(K-1)a,
\]
using $1+R_{\min}=(K-1)/(a\max_{|E(G')|=m}S_{G'})$ from Theorem~\ref{th:minimax}. (If an algorithm stops with $|E(G)|<m$, adding edges can only decrease $\risk_{\mathrm B}(G)$ by the law of total variance.)

Now fix any adaptive procedure. For each $\xi$ and each $m$-tuple $\vec e$ of distinct edges with edge set $G$, set $q(\vec e\mid\xi,A_{\vec e})=\prod_{t=1}^m Q_t(e_t\mid\xi,e_1,A_{e_1},\dots,e_{t-1},A_{e_{t-1}})\geq 0$. Both $q(\vec e\mid\xi,A_{\vec e})$ and $\psi(\xi,\vec e,A_{\vec e})$ are $\sigma(A|_G)$-measurable, so conditioning on $A|_G$ term by term yields
\[
 \E\norm{\widehat f-f}_2^2
 =\E_\xi\sum_{\vec e}\E_A\!\left[q(\vec e\mid\xi,A_{\vec e})\,
  \E_A\!\left[\norm{\psi(\xi,\vec e,A_{\vec e})-f}_2^2\,\middle|\,A|_G\right]\right]
 \geq \frac{R_{\min}}{1+R_{\min}}(K-1)a\,\E_\xi\E_A\!\left[\sum_{\vec e}q(\vec e\mid\xi,A_{\vec e})\right].
\]
Summing backward from $e_m$ to $e_1$ gives $\sum_{\vec e}q(\vec e\mid\xi,A_{\vec e})=1$ for every $(\xi,A)$, establishing the lower bound. Equality holds for a fixed maximizing graph $G^\star$ and $\widehat f^\star=\E[f\mid A|_{G^\star}]=aB^\top\Sigma_{G^\star}^{-1}z=\frac{aS_{G^\star}}{K-1}W^\star z=\frac{1}{1+R_{\min}}W^\star z$.

\lead{Proof of Theorem~\ref{th:adaptive}(ii), weak-margin / unbounded regime.}
For $\eta\in(0,1)$, draw $A\sim\pi_{a',b'}$ with $a'=(1-\eta)a$ and $b'=(1-\eta)b$ (which preserves $r=b/a$ and $R_{\min}$). Under $\pi_{a',b'}$, $(K-1)a(A)/a'=\norm{f}_2^2/a'\sim\chi^2_{K-1}$ and $d_C b(A)/b'=\norm{c_K}_2^2/b'\sim\chi^2_{d_C}$ with $d_C=(K-1)(K-2)/2$. By Lemma~1 of \citet{laurent2000}, $\mathbb P(\chi^2_d-d\geq 2\sqrt{dt}+2t)\leq e^{-t}$ for all $t>0$. Setting $t=\eta^2 d/8$ gives $2\sqrt{dt}+2t=(\eta/\sqrt 2+\eta^2/4)d<\eta d\leq\frac{\eta}{1-\eta}d$ for all $\eta\in(0,1)$ (as $1/\sqrt 2+1/4<0.96<1$), so
\[
 \mathbb P(a(A)>a)\leq e^{-\eta^2(K-1)/8},\qquad
 \mathbb P(b(A)>b)\leq e^{-\eta^2(K-1)(K-2)/16}.
\]
Each entry $A_{ij}$ ($i<j$) is $\mathcal N(0,(1-\eta)\sigma_A^2)$ with $\sigma_A^2=2a+(1-2/K)b\leq 2a+b$, so a union bound over $N<K^2/2$ pairs gives $\mathbb P(\max_{i<j}|A_{ij}|>\tfrac12)\leq K^2 e^{-1/(8\sigma_A^2)}$. Let $\mathcal E=\{A\in\mathcal A_{\le a,\le b}\}$ and $\delta=\mathbb P(\mathcal E^c)\leq e^{-\eta^2(K-1)/8}+e^{-\eta^2(K-1)(K-2)/16}+K^2 e^{-1/(8\sigma_A^2)}$ (omitting the last term if the entry cap is dropped).

Given any adaptive $m$-query estimator $\widehat f$, let $\widetilde f=\Pi_{B_0}(\widehat f)$ be its Euclidean projection onto $B_0=\{v\in\R^K:\norm{v}_2\leq\sqrt{(K-1)a}\}$. On $\mathcal E$, $f\in B_0$, so $\norm{\widetilde f-f}_2\leq\norm{\widehat f-f}_2$. On $\mathcal E^c$, $\norm{\widetilde f-f}_2^2\leq 2(K-1)a+2\norm{f}_2^2$. Since $\E\norm{f}_2^4=(a')^2(K-1)(K+1)\leq 2(K-1)^2 a^2$ for $K\geq 3$, Cauchy--Schwarz yields $\E[\norm{\widetilde f-f}_2^2\mathbf 1_{\mathcal E^c}]/[(K-1)a]\leq 2\delta+2\sqrt 2\sqrt\delta\leq 5\sqrt\delta$. Applying Part~(i) to $\widetilde f$ gives the non-asymptotic bound
\[
 \sup_{A\in\mathcal A_{\le a,\le b}}\frac{\E\norm{\widehat f-f}_2^2}{(K-1)a}
 \;\geq\;(1-\eta)\frac{R_{\min}}{1+R_{\min}}-5\sqrt\delta.
\]
Choosing $\eta=8\sqrt{\log K/(K-1)}$ (for large $K$ so $\eta<1$) and assuming either no entry cap or $2a+b\leq(80\log K)^{-1}$ makes $\delta\leq 3K^{-8}$ (for $K\geq 4$), so $5\sqrt\delta<9K^{-4}$. Meanwhile, for every $1\leq m\leq\binom K2-1$ and $K>r$, $R_{\min}\geq R_{\mathrm J}\geq r[\frac{K-1}{K(K-1)-2}-\frac1K]>2r/K^3$, so $R_{\min}/(1+R_{\min})\geq\min(\tfrac12,r/K^3)$. Hence $5\sqrt\delta=O_r(K^{-1})\,R_{\min}/(1+R_{\min})=o_r(R_{\min}/(1+R_{\min}))$, proving the first bullet.

\lead{Proof of Theorem~\ref{th:adaptive}(ii), arbitrary feasible bounded entries.}
Let $p_L(x)=\frac1L\cos^2(\frac{\pi x}{2L})\mathbf 1_{|x|\leq L}$ be the $C^1(\R)$ cosine-squared density \citep{gill1995}, which vanishes with zero derivative at $\pm L$, has variance $c_0L^2$ ($c_0=\frac13-\frac{2}{\pi^2}$) and Fisher information $I(p_L)=\pi^2/L^2=\kappa/(c_0L^2)$ ($\kappa=\pi^2c_0=\frac{\pi^2}{3}-2$). Fix feasible $(a,b)$ with $K>\max(r,4)$; since $2(a-b/K)+b=2a+(1-2/K)b\leq\frac14$, Cauchy--Schwarz gives $(2\sqrt{a-b/K}+\sqrt b)^2\leq (2+1)[2(a-b/K)+b]\leq\frac34$. Setting $\gamma=\min\{1,c_0/[4(2\sqrt{a-b/K}+\sqrt b)^2]\}$, we have $\gamma\geq c_0/3$ and $\gamma/\kappa\geq c_0/(3\pi^2c_0)=1/(3\pi^2)$. Put $\tilde a=\gamma a\leq a$ and $\tilde b=\gamma b\leq b$, so $\mathcal A_{\le\tilde a,\le\tilde b}\subseteq\mathcal A_{\le a,\le b}$ and $\tilde b/\tilde a=r$.

For $\eta\in[4/K,\tfrac12)$, set $b_0=(1-\eta)\tilde b$, $a_0=(1-\eta)(\tilde a-\tilde b/K)>0$, $L_u=\sqrt{a_0/c_0}$ and $L_E=\sqrt{b_0/c_0}$. Then $2L_u+L_E=\sqrt{(1-\eta)\gamma/c_0}\,(2\sqrt{a-b/K}+\sqrt b)\leq\frac12$. Draw $u_1,\dots,u_K\stackrel{\text{i.i.d.}}{\sim}p_{L_u}$ independently of $E_{ij}\stackrel{\text{i.i.d.}}{\sim}p_{L_E}$ ($1\leq i<j\leq K$, $E_{ji}=-E_{ij}$, $E_{ii}=0$), and set $A_{ij}=u_i-u_j+E_{ij}$. Deterministically, $A=-A^\top$ and $|A_{ij}|\leq 2L_u+L_E\leq\frac12$ for all $i,j$. Moreover $f=Hu+\bar E$ where $\bar E=\frac1K B_K^\top E_K$, and $C=P_{\mathcal C}E_K$, giving $\E[a(A)]=a_0+b_0/K=(1-\eta)\tilde a$ and $\E[b(A)]=b_0=(1-\eta)\tilde b$.

\emph{Adaptive van Trees bound.} Let $\widetilde f=\Pi_{B_{\tilde a}}(\widehat f)$ project $\widehat f$ onto $B_{\tilde a}=\{v:\norm{v}_2\leq\sqrt{(K-1)\tilde a}\}$. Write $H_m=(\xi,\vec e,z)$ with realized distinct edge set $G$ and complement $\bar G=E(K_K)\setminus G$. Since $z=B_Gu+E_G$, we decompose $f=M(G)u+\frac1K B_G^\top z+\frac1K B_{\bar G}^\top E_{\bar G}$, where $M(G)=H-\frac1K L_G$. Conditional on $(u,H_m)$, the unqueried entries $E_{\bar G}$ remain i.i.d.\ $\sim p_{L_E}$ (as $Q_t$ and $z$ depend only on $\xi,u,E_G$), so $\frac1K B_{\bar G}^\top E_{\bar G}$ is conditionally mean-zero with conditional squared norm $\frac{b_0}{K^2}\tr(B_{\bar G}^\top B_{\bar G})=\frac{2b_0}{K^2}(\binom K2-m)$. With $\widehat\theta=\widetilde f-\frac1K B_G^\top z$, orthogonality gives
\[
 \E\norm{\widetilde f-f}_2^2
 =\E\norm{\widehat\theta-M(G)u}_2^2+\frac{2b_0}{K^2}\!\left(\binom K2-m\right).
\]
For fixed $\xi$ and distinct $\vec e$, the joint density of $(u,\vec e,z)$ given $\xi$ is
\[
 p(u,\vec e,z\mid\xi)=\!\left(\prod_{t=1}^m Q_t(e_t\mid\xi,e_{<t},z_{<t})\right)\!
 \left(\prod_{i=1}^K p_{L_u}(u_i)\right)\!
 \left(\prod_{t=1}^m p_{L_E}(z_t-(u_{i_t}-u_{j_t}))\right),
\]
where $e_t=(i_t,j_t)$. Because $Q_t$ is independent of $u$, the score is $\nabla_u\log p=g_0+\sum_{t=1}^m s_t(e_{i_t}-e_{j_t})$ with $g_0=\nabla_u\log\prod_i p_{L_u}(u_i)$ and $s_t=-p_{L_E}'(E_{e_t})/p_{L_E}(E_{e_t})$. Since $e_t\notin\{e_1,\dots,e_{t-1}\}$, conditional on $\mathcal F_{t-1}=(u,\xi,e_{\leq t},z_{<t})$ we have $E_{e_t}\sim p_{L_E}$, so $\E[s_t\mid\mathcal F_{t-1}]=0$ and $\E[s_t^2\mid\mathcal F_{t-1}]=I_E=\kappa/b_0$. All cross terms vanish, yielding Fisher information $\mathcal I=\E[\nabla_u\log p\,(\nabla_u\log p)^\top]=I_uI_K+I_E\bar L$, where $I_u=\kappa/a_0$ and $\bar L=\E[L_G]\preceq KH$ satisfies $\bar L\one=0$ and $\tr(\bar L)=2m$.

Hold $(\xi,\vec e,z)$ fixed. Because $p_{L_u},p_{L_E}\in C^1(\R)$ vanish with zero derivative at their support endpoints and $\widehat\theta$ is uniformly bounded (independent of $u$), coordinate-wise integration by parts over $[-L_u,L_u]^K$ has zero boundary terms and gives, for any constant matrix $D\in\R^{K\times K}$,
\[
 \E\langle \widehat\theta-M(G)u,\;D\nabla_u\log p\rangle
 =\tr\!\big(D^\top\E[M(G)]\big)=\tr\!\big(D^\top(H-\tfrac1K\bar L)\big).
\]
Choosing $D=(H-\tfrac1K\bar L)\mathcal I^{-1}$ (which commutes with $H$ and $\bar L$) and applying Cauchy--Schwarz gives $\E\norm{\widehat\theta-M(G)u}_2^2\geq\tr((H-\tfrac1K\bar L)^2\mathcal I^{-1})$. Let $\mu_1,\dots,\mu_{K-1}\in[0,K]$ be the eigenvalues of $\bar L$ on $\one^\perp$ (so $\sum_j\mu_j=2m$ and $\sum_j(1-\mu_j/K)=\frac2K(\binom K2-m)$). Adding the unqueried-edge term and using $\kappa>1$ and $a_{\mathrm{eff}}=a_0+b_0/K=(1-\eta)\tilde a$ yields
\[
 \E\norm{\widetilde f-f}_2^2
 \geq \sum_{j=1}^{K-1}\!\left[\frac{(1-\mu_j/K)^2}{\kappa/a_0+\kappa\mu_j/b_0}+\frac{b_0}{K}\!\left(1-\frac{\mu_j}{K}\right)\right]
 \geq \frac{a_{\mathrm{eff}}}{\kappa}\sum_{j=1}^{K-1}\!\left(1-a_{\mathrm{eff}}q_{\mathrm{eff}}(\mu_j)\right),
\]
where the algebraic identity $\frac{(1-\mu/K)^2}{1/a_0+\mu/b_0}+\frac{b_0}{K}(1-\mu/K)=a_{\mathrm{eff}}(1-\frac{a_{\mathrm{eff}}\mu}{b_0+a_0\mu})$ holds directly and $a_{\mathrm{eff}}q_{\mathrm{eff}}(\mu)=\mu/[r+(1-r/K)\mu]=aq(\mu)$ is concave on $[0,K]$ for $K>r$. By Jensen's inequality with $\bar\mu=2m/(K-1)$,
\[
 \frac{\E\norm{\widetilde f-f}_2^2}{(K-1)\tilde a}
 \;\geq\;\frac{1-\eta}{\kappa}\big(1-aq(2m/(K-1))\big)
 =\frac{1-\eta}{\kappa}\,\frac{R_{\mathrm J}}{1+R_{\mathrm J}}.
\]

\emph{Explicit concentration of $a(A)$ and $b(A)$.}
We decompose both quadratic functionals into sums of independent bounded variables so plain Hoeffding's inequality applies directly:
\begin{enumerate}[leftmargin=1.5em,itemsep=2pt,topsep=2pt,parsep=0pt]
\item \emph{Cyclic energy $b(A)$:} Since $P_{\mathcal C}$ is an orthogonal projection, $\norm{C}_F^2=2\norm{P_{\mathcal C}E_K}_2^2\leq 2\norm{E_K}_2^2=2\sum_{i<j}E_{ij}^2$, so $b(A)\leq\frac{K}{K-2}\cdot\frac1N\sum_{i<j}E_{ij}^2$. The variables $E_{ij}^2\in[0,L_E^2]$ are independent with mean $b_0=(1-\eta)\tilde b$. Because $\eta\geq 4/K$, the event $b(A)>\tilde b$ implies $\frac1N\sum_{i<j}(E_{ij}^2-b_0)>(\eta-2/K)\tilde b\geq\frac\eta2\tilde b$. By Hoeffding's inequality and $L_E^2\leq\tilde b/c_0$,
\[
 \mathbb P(b(A)>\tilde b)\;\leq\;\exp\!\left(-\frac{2N(\frac\eta2\tilde b)^2}{L_E^4}\right)
 \;\leq\;\exp\!\left(-\frac{c_0^2\eta^2 K(K-1)}{4}\right).
\]
\item \emph{Additive energy $a(A)$:} By the triangle inequality and $\norm{Hu}_2\leq\norm{u}_2$, $\norm{f}_2\leq\norm{u}_2+\norm{\bar E}_2$. Since $1-\sqrt{1-\eta/3}\geq\eta/6$, the event $a(A)>\tilde a$ implies either $\norm{u}_2^2>(1-\eta/3)(K-1)\tilde a$ or $\norm{\bar E}_2^2>\frac{\eta^2}{36}(K-1)\tilde a$.
\begin{itemize}[leftmargin=1.2em,itemsep=1pt,topsep=1pt]
\item For $\norm{u}_2^2=\sum_{i=1}^K u_i^2$, the terms $u_i^2\in[0,L_u^2]$ are independent with total mean $Ka_0\leq K(1-\eta)\tilde a$. For $\eta\geq 4/K$, the excess $(1-\eta/3)(K-1)\tilde a-Ka_0\geq(\frac23\eta K-1)\tilde a\geq\frac\eta3 K\tilde a$. By Hoeffding's inequality and $L_u^2\leq\tilde a/c_0$,
\[
 \mathbb P\big(\norm{u}_2^2>(1-\tfrac\eta3)(K-1)\tilde a\big)
 \;\leq\;\exp\!\left(-\frac{2(\frac\eta3 K\tilde a)^2}{KL_u^4}\right)
 \;\leq\;\exp\!\left(-\frac{2c_0^2\eta^2 K}{9}\right).
\]
\item For $\norm{\bar E}_2^2\leq K\max_{1\leq i\leq K}\bar E_i^2$, each $\bar E_i=\frac1K\sum_{j\neq i}E_{ij}$ averages $K-1$ independent mean-zero variables in $[-L_E,L_E]$. By Hoeffding's inequality and a union bound over $i=1,\dots,K$,
\[
 \mathbb P\!\left(\norm{\bar E}_2^2>\frac{\eta^2}{36}(K-1)\tilde a\right)
 \;\leq\;2K\exp\!\left(-\frac{K^2\cdot\frac{\eta^2}{36}\frac{K-1}{K}\tilde a}{2(K-1)L_E^2}\right)
 \;\leq\;2K\exp\!\left(-\frac{c_0\eta^2 K}{72r}\right).
\]
\end{itemize}
\end{enumerate}
Let $\mathcal E_{\mathrm{vt}}=\{A\in\mathcal A_{\le\tilde a,\le\tilde b}\}$ and $\delta_{\mathrm{vt}}=\mathbb P(\mathcal E_{\mathrm{vt}}^c)$. On $\mathcal E_{\mathrm{vt}}^c$, we have deterministically $\norm{f}_2^2\leq 2\norm{Hu}_2^2+2\norm{\bar E}_2^2\leq 2K(L_u^2+L_E^2)\leq\frac{2K(1+r)\tilde a}{c_0}$, so for $K\geq 4$, $\norm{\widetilde f-f}_2^2/[(K-1)\tilde a]\leq 2+\frac{16(1+r)}{3c_0}$. Combining with the van Trees bound and $\mathcal A_{\le\tilde a,\le\tilde b}\subseteq\mathcal A_{\le a,\le b}$ gives
\[
 \sup_{A\in\mathcal A_{\le a,\le b}}\frac{\E\norm{\widehat f-f}_2^2}{(K-1)a}
 \;\geq\;\gamma\!\left[\frac{1-\eta}{\kappa}\frac{R_{\mathrm J}}{1+R_{\mathrm J}}
  -\!\left(2+\frac{16(1+r)}{3c_0}\right)\!\delta_{\mathrm{vt}}\right].
\]
Setting $\eta=\sqrt{\max(45/(2c_0^2),432r/c_0)\,\log K/K}$ (for large $K$ so $\eta<\frac12$; note $\eta>4/K$ automatically) makes $\delta_{\mathrm{vt}}\leq 4K^{-5}=o_r(K^{-3})=o_r(R_{\mathrm J}/(1+R_{\mathrm J}))$ for all $1\leq m<\binom K2$, proving the second bullet. In particular, once $K$ is large enough that $(1-\eta)\gamma/\kappa-O_r(K^{-5})/[R_{\mathrm J}/(1+R_{\mathrm J})]\geq 1/(4\pi^2)$, any estimator with normalized worst-case error $\epsilon\leq(8\pi^2)^{-1}$ obeys $R_{\mathrm J}/(1+R_{\mathrm J})\leq 4\pi^2\epsilon\leq\frac12$, whence $R_{\mathrm J}\leq 8\pi^2\epsilon$ and $m\geq rK(K-1)/[2(8\pi^2K\epsilon+r)]$.

\lead{Exact-shell boundary counterexample.}
For a transitive tournament with $A_{ij}=\frac12$ when $i<j$, $f_i=\frac{K+1-2i}{2K}$, so $\norm{f}_2^2=\frac{K^2-1}{12K}$, $a=\frac{K+1}{12K}$, $\norm{A}_F^2=\frac{K(K-1)}{4}$, $\norm{C}_F^2=\norm{A}_F^2-2K\norm{f}_2^2=\frac{(K-1)(K-2)}{12}$, and $b=\frac{1}{12}$. Conversely, any $A\in\mathcal A_{a,b}$ at $(a,b)=(\frac{K+1}{12K},\frac{1}{12})$ satisfies $\frac{\norm{A}_F^2}{K(K-1)}=2a+(1-2/K)b=\frac14$ and $|A_{ij}|\leq\frac12$, forcing $|A_{ij}|=\frac12$ for all $i\neq j$. Its out-degrees $s_i=Kf_i+\frac{K-1}{2}$ are majorized by $(0,1,\dots,K-1)$ \citep{landau1953}; strict convexity of $x\mapsto(x-\frac{K-1}{2})^2$ implies $\sum_i(s_i-\frac{K-1}{2})^2\leq\frac{K(K^2-1)}{12}$ with equality if and only if $A$ is transitive. Merge sort identifies the order in at most $K\lceil\log_2 K\rceil$ adaptive comparisons and recovers $f$ with zero error, whereas $R_{\min}\geq r[\frac{K-1}{2K\lceil\log_2 K\rceil}-\frac1K]=\Omega(1/\log K)$ at that budget.

\section{Reconstruction experiments}\label{app:replay}
\lead{Graph enumeration.}
The NetworkX graph atlas contains 1,044 isomorphism classes on seven vertices. For each representative we attach an eighth vertex with each of the $2^7$ possible neighborhoods. Deleting a vertex from an arbitrary eight-vertex graph proves coverage. Repeated graphs do not affect maxima. For the uniform random graph calculation we weight each extension of a representative $H_7$ by $7!/|\mathrm{Aut}(H_7)|$. This restores labeled frequencies because all vertex labelings of the seven-vertex subgraph induce the same multiset of extension spectra. The total weight for twelve edges is $\binom{28}{12}$. We compute Laplacian spectra in double precision and treat eigenvalues below $10^{-9}$ in absolute value as zero.

For both pilots one optimal edge set is $01,03,06,12,14,23,27,35,45,46,57,67$, where $ij$ denotes $\{i,j\}$. The supplement records maximizers at every budget from one to 28. Calibrating the cube on the pilot reduces its predicted error from 0.15886 to 0.15826 for PairRM and from 0.11878 to 0.11660 for Qwen 7B. Calibration costs $120\times28=3{,}360$ extra comparisons per judge. The fixed cube skips this step.

\lead{Replay data.}
The archive contains 60 complete $64\times64$ payoff matrices from an earlier Qwen2.5-1.5B-Instruct experiment scored by PairRM in both orders. It includes 30 UltraFeedback instructions and 30 open-ended prompts covering value trade-offs, teaching, advice, creative work and cultural context. Each prefix redefines the dense target over its own $K$ answers. Sizes share the same prompts and nested responses.

\begin{table}[ht]
\centering\small
\caption{\textbf{Target NMSE on archived slates.} The middle two columns use the same spectral rule with different graph distributions. The final column reports the percentage reduction of the fixed cube relative to uniform HT with a paired 95\% prompt interval.}
\label{tab:scale}
\begin{tabular*}{\linewidth}{@{\extracolsep{\fill}}rrrrrrrr@{}}
\toprule
$K$ & Pairs & Uniform & \multicolumn{2}{c}{Spectral, $s=1$} & Cube & Fixed & Reduction (\%)\\
\cmidrule(lr){4-5}
 & $m/N$ & HT & Uniform & Regular & LS & cube & [95\% interval]\\
\midrule
8 & 12/28 & .3927 & .2102 & .1644 & .1638 & .1557 & $60.4\;[58.8,61.7]$\\
16 & 32/120 & .4379 & .2080 & .1666 & .1686 & .1608 & $63.3\;[62.3,64.2]$\\
32 & 80/496 & .4344 & .1904 & .1566 & .1619 & .1548 & $64.4\;[63.4,65.2]$\\
64 & 192/2016 & .4065 & .1670 & .1408 & .1469 & .1413 & $65.2\;[64.3,66.1]$\\
\bottomrule
\end{tabular*}
\end{table}

\lead{Graph distributions.}
We compare a uniform $m$-edge graph and a random $d$-regular graph, including disconnected draws. At $K=8$ we use the exact labeled weights above, restricting the regular law to cubic graphs. At each larger size we approximate each law by 4,096 draws, using NetworkX's random regular graph generator for the regular law. Spectral weights use $s=1$ and normalize the trace in expectation as in Appendix~\ref{app:ht}. The cube has a fixed trace. The closeness of regular graphs to the cube suggests that balancing degrees explains much of the gain from choosing a graph.

\lead{Checks.}
We draw 60 prompt indices with replacement 10,000 times, sharing each draw across methods and recomputing the ratio of total errors. At $K=8$ we also enumerate every vertex permutation on every slate. Mean fixed-cube targets agree with full targets to within $10^{-11}$ per coordinate. At all four sizes, direct replay with 512 assignments and 512 uniform edge sets per prompt agrees with the respective analytic NMSEs to within 0.0011.

\section{Measuring gradient error}\label{app:grad}
Let $J=\partial(Hd_\theta)/\partial\theta$ have one row per response and set $M=JJ^\top$. At the generating checkpoint we have $d_\theta=0$. The dense gradient is $-2\eta J^\top f/K$ and the gradient error is $-2\eta J^\top(\widehat f-f)/K$. The common scale cancels in \eqref{eq:gnmse}. The dense energy for a slate is then $f^\top M f$, and we average $(\widehat f-f)^\top M(\widehat f-f)$ over all 40,320 cube assignments. Replacing Euclidean products in \eqref{eq:ht} with products induced by $M$ gives the uniform HT numerator
\[
 \frac{N-m}{m(N-1)}\left(N\sum_e v_e^\top M v_e-f^\top M f\right).
\]
This evaluates both methods on the same complete payoff matrix.

For each judge and round, we take the first 22 instruction and ten quantitative prompts in the shuffled order of the dense seed-42 run. We match prompts across judges within a round. We compute log-probability gradients over all parameters in single precision and accumulate inner products in double precision, one parameter block at a time. On the first two slates in each group, we independently backpropagate the dense loss, one HT draw and three cube assignments. The largest absolute discrepancy in gradient inner products, divided by the product of the two norms with a $10^{-6}$ floor, is below $1.11\times10^{-5}$.

\section{Online training and evaluation}\label{app:protocol}
\lead{Prompts and responses.}
We use UltraFeedback instructions \citep{cui2024ultrafeedback} from the SPPO prompt release \nolinkurl{UCLA-AGI/data-mistral-7b-instruct-sppo-iter1} and quantitative questions from GSM8K \citep{gsm}. We reserve the first 84 and 36 training examples respectively for the calibrated method. In each round we take the next 350 and 150 prompts and shuffle them together. The quantitative prompt requests a step-by-step solution and a final number prefixed by four hash marks. For seeds 42, 123 and 768 we sample at unit temperature and top-$p$ of one with a 512-token cap. Generation batches contain 16 prompts at $K=8$ and eight at $K=16$.

\lead{Policy updates.}
Every round starts from its own reference checkpoint. We sum response-token log probabilities with a 2,048-token context, set $\eta=1{,}000$ and keep targets fixed for one pass. We train all parameters in bfloat16 with compensated AdamW, peak learning rate $2\times10^{-6}$, zero weight decay, six warmup steps, linear decay and gradient norm clipping at one. The trainer accumulates eight prompts per update and takes 62 steps per round. It scores all 500 prompts, with no optimizer step for the final four. We evaluate the third checkpoint in every run.

\lead{Pairwise judges.}
PairRM applies a sigmoid to the score difference. Qwen uses a sigmoid of the difference between the next-token logits for A and B. The instruction asks for correctness, completeness, clarity and instruction following, discourages rewarding length alone and requests a single letter. We retain up to 220 words of the prompt and 320 words from each answer, keeping both ends of longer texts, then cap tokenized input at 2,048 tokens. In \eqref{eq:gap}, $p_{\rm sym}(i\succ j)=(p_{ij}+1-p_{ji})/2$.

\lead{Evaluation panels.}
The first panel uses zero-based instruction rows 15,000--15,149 and quantitative test rows 300--349. All policies answer greedily with a 768-token cap. Challengers are the initial policy, its concise and thorough prompt variants, Qwen2.5-7B-Instruct and Llama-3.1-Tulu-3-8B-SFT \citep{tulu}. Qwen 7B maximizes the empirical mean advantage against all 33 checkpoints. Its performance against the initial controls motivated fixing it as the sole challenger for the fresh panel. It also serves as the training judge in one condition. The evaluation judge is a distinct 14B model from the same family.

The fresh panel takes 750 instructions starting at row 15,150 and 250 quantitative test prompts starting at row 350, skipping duplicates after whitespace normalization against the pilot, training and earlier evaluation prompts. For each seed we also compare a method's answer to the corresponding dense answer using Skywork-Reward-Llama-3.1-8B-v0.2. Each answer receives a scalar score. For a length sensitivity check, we regress the paired reward difference on the character-count difference with an intercept and remove only the fitted slope term. In Table~\ref{tab:policy} order, the fixed cube's fresh-panel win rates of 54.2, 52.6 and 57.3\% become 53.1, 50.2 and 55.3\%.

\subsection{Paired uncertainty}\label{app:intervals}
For Tables~\ref{tab:grad} and~\ref{tab:contrasts} and Figure~\ref{fig:cost}, we draw 10,000 bootstrap samples of prompts within each source, sharing each draw across methods and seeds. For gradients we recompute the ratio of sums. For policies we average over prompts, maximize over challengers within each seed and method, then average paired differences across seeds. We report the 2.5th and 97.5th percentiles. The prompt intervals condition on the observed checkpoints. To assess sensitivity to training variability, we also resample three matched seed indices with replacement for each prompt draw. With three seeds these intervals have limited resolution.

\begin{table}[ht]
\centering\small
\caption{\textbf{Fresh-panel challenger gap differences in percentage points.} Columns 42, 123 and 768 show individual paired differences. The last two columns vary the units resampled. Negative values favor the fixed cube.}
\label{tab:contrasts}
\begin{tabular*}{\linewidth}{@{\extracolsep{\fill}}llrrrrr@{}}
\toprule
Training & Comparator & 42 & 123 & 768 & Prompts & Seeds and prompts\\
\midrule
PairRM, 8 & Uniform HT & $-0.44$ & $-3.09$ & $-2.04$ & $[-2.86,-0.85]$ & $[-3.61,-0.07]$\\
Qwen, 8 & Uniform HT & $-2.47$ & $+0.89$ & $-2.39$ & $[-2.36,-0.27]$ & $[-3.48,+1.07]$\\
PairRM, 16 & Uniform HT & $-2.62$ & $-0.62$ & $-2.04$ & $[-2.79,-0.70]$ & $[-3.40,-0.09]$\\
\midrule
PairRM, 8 & Dense & $-0.15$ & $-1.95$ & $-0.31$ & $[-1.87,+0.23]$ & $[-2.48,+0.80]$\\
Qwen, 8 & Dense & $+0.88$ & $-1.75$ & $-3.05$ & $[-2.42,-0.20]$ & $[-3.66,+1.12]$\\
PairRM, 16 & Dense & $+0.21$ & $+2.86$ & $-1.60$ & $[-0.56,+1.54]$ & $[-1.85,+3.01]$\\
\bottomrule
\end{tabular*}
\end{table}

\subsection{Time and query accounting}\label{app:timing}
Hours sum generation, judging and fitting across three rounds and three seeds on single-H200 jobs. We charge shared first-round generation to each method. Fitting includes reference log probabilities when computed in the training stage. Reuse of cached reference probabilities can reduce fitting time. We exclude calibration, evaluation, scheduling and restarts. Each method scores 4,500 slates. At eight responses the fixed cube uses 54,000 unordered pairs versus 126,000 for dense training, a 57.1\% reduction. At sixteen the counts are 144,000 and 540,000, a 73.3\% reduction.

For a timing check, hold generation and fitting times at their dense values. If judging accounts for fraction $J$ of dense time and the sparse judge takes fraction $\alpha$ of the dense judging time, the saving is $J(1-\alpha)$. The measured judging times alone imply savings of 26.7\%, 25.9\% and 46.9\% in Table~\ref{tab:policy} order. The two sparse schedules have the same query count within each setting. The time benefit comes from using fewer pairs, while the choice of schedule and weights determines reconstruction error.

\end{document}